\documentclass[12pt,letterpaper]{article}
\usepackage[letterpaper,margin=1in]{geometry}
\usepackage[utf8]{inputenc}

\usepackage{enumerate}
\usepackage{enumerate}
\usepackage{comment}
\usepackage{todonotes}
\usepackage{subcaption}
\RequirePackage{amssymb}
\RequirePackage{amsfonts}
\RequirePackage{amsmath}
\RequirePackage{mathrsfs}
\RequirePackage[colorlinks=true, linkcolor=blue, citecolor=blue, urlcolor=blue]{hyperref}
\RequirePackage{fancyhdr}
\RequirePackage{manyfoot}
\RequirePackage{booktabs}
\RequirePackage{algorithm}
\RequirePackage{algorithmicx}
\RequirePackage{algpseudocode}
\RequirePackage{listings}
\RequirePackage{url}
\RequirePackage{natbib}
\RequirePackage{doi}
\usepackage{amsthm}
\usepackage{bm}  
\usepackage{microtype}
\newtheorem{theorem}{Theorem}[section] 
\newtheorem{proposition}[theorem]{Proposition} 
\newtheorem{corollary}[theorem]{Corollary}

\newtheorem{example}{Example}[section]
\newtheorem{remark}{Remark}

\newcommand{\calI}{\mathcal{I}}

\newcommand{\TT}{\mathsf{T}}

\usepackage{authblk}

\title{Tree-based transformed gradient boosting}
\date{}

\author[1]{{\L}ukasz Delong}
\author[2]{Mathias Lindholm}
\author[2]{Taariq Nazar\thanks{Corresponding author: \texttt{taariq.nazar@math.su.se}.}}
\author[3]{Henning Zakrisson}
\affil[1]{Department of Statistics and Econometrics, University of Warsaw}
\affil[2]{Department of Mathematics, Stockholm University}
\affil[3]{Independent Researcher, Stockholm, Sweden}

\begin{document}

\maketitle

\begin{abstract}
Boosting algorithms such as gradient boosting machines (GBMs), NgBoost, and
XGBoost are typically analyzed in isolation, despite all performing gradient
descent. We introduce transformed gradient boosting (TGB), a framework that
unifies them through their choice of descent direction, and which allows their
convergence properties to be studied in a single setting. When using
trees as base learners, we provide necessary and sufficient
conditions for in-sample loss improvement and convergence, which in turn yield
alternative proofs of these properties for GBMs and XGBoost. The same results
show that NgBoost is not guaranteed to converge unless weighting is included
when fitting the tree-based base learners. This is illustrated
explicitly with a simple example and a simulation study. By introducing
appropriate weights, we further show that the adjusted NgBoost method (WNGB) can be
viewed as a version of XGBoost. That is, WNGB uses Hessians given by expected
Fisher information matrices whereas XGBoost uses the corresponding observed
Fisher information matrices.

Finally, since the loss functions often used in practice are given by the
negative log-likelihoods of exponential dispersion family (EDF) models, we
explicitly show how to estimate the parameters of this model using the TGB
framework.
\end{abstract}


\section{Introduction}
\label{sec:introduction}

Gradient boosting machines (GBMs) \cite{friedman2001greedy} are ensemble methods
that build predictive models by combining base learners in a stage-wise additive
manner by means of functional gradient descent. GBMs and their variants dominate
practical use on tabular data due to their strong predictive performance and
perform well in comparison to other methods e.g.,~deep learning methods
\citep{grinsztajn2022tree, shwartz2022tabular}. 

Despite GBMs and their variants being gradient descent methods, they have been
motivated using different principles, and are developed and analyzed
independently. In particular, they share a common idea of using scaled or
transformed versions of gradients as pseudo-responses. For instance, GBMs use
the gradients themselves as pseudo-responses, NgBoost \citep{duan2020ngboost},
motivated by information geometric arguments, uses natural gradients as
pseudo-responses and XGBoost \citet{chen2016xgboost} use gradients scaled by the
inverse of the Hessian as pseudo-responses. However, despite their
commonalities, consistency of these methods, i.e., whether the predictors
produced by these methods are optimal, has not been studied in a unified
manner.

Existing work on consistency of boosting methods is either too
general and assumes properties of the boosting algorithm that are difficult to verify
or restricted to specific algorithms not applicable to other cases. For
instance, \cite{zhang2005boosting} provide general boosting results given
strict assumptions on the boosting algorithm. These assumptions are non-trivial to verify in
practice, e.g., assuming the boosting algorithm has the ability to reach the
minimum of the empirical loss for the class of base learners and a given loss function.
Further, their analysis primarily focuses on the classification setting.
Conversely, more specific studies, such as
\cite{buhlmann2003boosting,grubb2011generalized}, restrict their results to
particular boosting algorithms applied to certain loss functions.

Establishing consistency requires controlling two distinct
quantities: in-sample convergence (whether the method is able to minimize the
empirical loss) and uniform convergence (which measures the susceptibility of
the method to overfitting). Both must be controlled to establish consistency. The
latter has received significant attention in the literature and can be established using techniques from empirical process theory, see e.g.,
\cite{shalev2014understanding}[Part IV]. While still being pivotal for proving consistency, the former has received
little attention in the settings used in practice, e.g., employing tree-based
base learners.

\subsection*{Contributions of the paper}

In this paper, we introduce a unifying framework for boosting
including GBMs, NgBoost, and XGBoost, which we refer to as transformed gradient
boosting (TGB). By using this framework we are able to analyze the in-sample
convergence properties of these methods in a unified manner. Specifically, we
provide necessary and sufficient conditions for in-sample convergence of
boosting methods when using tree-based base learners. Using these results, we show
that the tree-based NgBoost method \citep{duan2020ngboost} is not guaranteed to
converge in-sample unless particular weights are incorporated in the fitting
procedure. This is illustrated both using a simple analytical counterexample and a simulation study.
By adjusting the NgBoost method appropriately, we show that the adjusted NgBoost
method, denoted WNGB, fulfills the conditions for in-sample convergence. In addition, we show that WNGB 
can be seen as a version of XGBoost, where the Hessian is replaced by the corresponding expected Fisher information matrix.

Moreover, we explicitly show how to estimate the mean and dispersion parameters
of the exponential dispersion family (EDF) models using NgBoost and WNGB. In the NGB setting we
show that the natural gradients simplify considerably and become
\textit{sequentially separable}: that the mean parameter can be
estimated independently from the dispersion parameter, and that the dispersion parameter can be estimated
in a second step, given the estimated mean. Consequently simplifying the
estimation into two separate boosting procedures. However, in the WNGB setting,
sequential separability no longer holds in general.

Finally, we conclude the paper with an illustration of the performance of the
TGB method on real data.

\subsection*{Organization of the paper}

In Section~\ref{sec:boosting} we provide a short introduction to boosting,
gradient boosting machines (GBMs), and introduce the necessary notation used
throughout the paper. Section~\ref{sec:tgb} introduces our proposed framework,
the transformed gradient boosting (TGB) method. In Section~\ref{sec:tgb-trees}
we provide results for tree-based base learners applied to the TGB framework,
including necessary and sufficient conditions for in-sample loss improvement. In
Section~\ref{sec:tgb-multi-parameter} we show how multi-dimensional parameters
can be estimated using TGB and discuss different alternatives for how to perform
boosting updates in this case. In Section~\ref{sec:natural-gradient-boosting} we
discuss natural gradient boosting and provide examples when NgBoost fails to
converge in-sample. Due to this we introduce an adjusted weighted NgBoost (WNGB)
method, which is a special case of TGB, that does converge. In
Section~\ref{sec:edf-ngb} we show how to estimate the parameters of exponential
dispersion family (EDF) models using the NGB and WNGB, and show that natural
gradients simplify considerably for NGB in particular and become sequentially
separable. Finally, in Section~\ref{sec:experiments} we run the TGB method
applied to real data to illustrate the methods performance and the paper ends
with closing remarks and conclusions in Section~\ref{sec:conclusion}. 

\section{Boosting}
\label{sec:boosting}

Let \(  (x_i, y_i) _{i=1}^{n} \) be an i.i.d.~sample from a
distribution \( \mathbb{P} _{X,Y} \) on \( \mathbb{X} \times \mathbb{R} ^{k} \).
Further, assume that the conditional distribution \( Y \mid  X = x \),
\( P _{Y \mid X} = P _{\theta(X) } \) is parametrized by a function \( \theta :
\mathbb{X} \to \mathbb{R}^d \). The aim of boosting algorithms is to construct a
predictor \( \widehat{\theta }(x) \) that minimizes the expected loss
\begin{align}
   \label{eq:population-loss}
    L(f) = \mathbb{E} \left[ \ell(f (X); Y) \right], 
\end{align}
where the expectation is taken w.r.t.~the distribution \( \mathbb{P} _{X,Y} \)
and \( \ell(\cdot \,;\, \cdot) \) is the so called unit loss. Throughout the paper we
will assume that the unit loss is differentiable w.r.t.~the first argument. 

Since the distribution \( \mathbb{P} _{X,Y} \) is unknown and we only
have access to a finite sample, as a proxy for \eqref{eq:population-loss} we
instead minimize the empirical loss
\begin{align}
  \label{eq:empirical-loss}
  L_n(f) = \widehat{\mathbb{E}} _{n} \left[ \ell(f(X); Y) \right] := \frac{1}{n} \sum_{i=1}^{n} \ell(f(x_i); y_i).
\end{align}

Boosting algorithms are a class of ensemble methods that aim to minimize the
expected loss in \eqref{eq:population-loss} through minimizing the empirical loss
by iteratively updating a predictor \( \widehat{\theta } _{k} \). That is, the
current predictor in iteration \( k + 1\) is updated according to 
\[
  \widehat{\theta } _{k+1}(x) = \widehat{\theta}_k(x) - \gamma_{k+1} \widehat{b}_{k+1}(x),
\]
where the direction \( \widehat{b}_{k+1}(x) \) and step-size \( \gamma_{k+1} \)
are chosen to improve the empirical loss. 

We denote the class of directions as \( \mathcal{B}\) and name the elements of
\( \mathcal{B} \) as base learners.

Consequently, the predictor from boosting algorithms belong to the span of the base learners, i.e.,
\( \widehat{\theta } _{k} \in \operatorname{span}(\mathcal{B}) \) for all \( k
\), where 
\[
  \operatorname{span}(\mathcal{B}) = \left\{ f : f(x) = \sum_{j=1}^{m} \alpha_j
  b_j(x), b_j \in \mathcal{B}, m \in \mathbb{N}, \alpha_j \in \mathbb{R}
  \right\}.
\]
A boosting algorithm is said to be consistent if it is able to drive the excess risk,
defined as
\begin{align*}
  \mathcal{E} = \mathbb{E} _{ }\left[ \left\lvert L_n ( \widehat{\theta }
  _{k}) - \inf_{f \in \operatorname{span}(\mathcal{B})} L(f) \right\rvert
  \right],
\end{align*}
to zero as both the number of iterations \( k \) and the sample size \( n \)
grow \citep{zhang2005boosting}.

Since the excess risk can be bounded by the optimization and statistical error
as follows
\begin{align}
  \label{eq:excess-risk-decomposition}
   \mathcal{E} \leq \underbrace{\mathbb{E} _{ }\left[ \left\lvert
   L_n ( \widehat{\theta } _{k}) - \inf_{f \in \operatorname{span}(\mathcal{B})} L_n(f) \right\rvert
   \right]}_{\text{optimization error}} + \underbrace{\mathbb{E} \left[ \sup _{f \in
   \operatorname{span}(\mathcal{B})} \left\lvert L_n(f) - L(f) \right\rvert
   \right]}_{\text{statistical error}},
\end{align}
a boosting algorithm is consistent if both the optimization and statistical
error converge to zero as \( k \) and \( n \) grow. 

The statistical error relates to the susceptibility of the algorithm to overfit,
where techniques from empirical process theory can be applied to analyze this
error. In general, assumptions on the type of base learner and unit loss are
required, see e.g., \cite{zhang2005boosting, shalev2014understanding} for a
detailed discussion.

On the other hand, the optimization error relates to the algorithms ability to
find the global minimum of the empirical loss. The primary focus of this paper
is to establish results for when boosting algorithms are able to minimize the
optimization error. 

These quantities trade off against each other, and the goal is to find a balance
between the two.

Note that, above we assume that the true parameter function \(
\theta(x) \) belongs to the span of base learners, i.e., \( \theta(x) \in
\operatorname{span}(\mathcal{B}) \). If this is not the case, then an additional
approximation error term is present in the excess risk bound in 
\eqref{eq:excess-risk-decomposition} which constitutes a systematic error that
cannot be reduced. Therefore, choosing an appropriate class of base learners is
important in itself.


\subsection{Boosting as Gradient Descent}

It is established in e.g.~\cite{mason1999boosting, friedman2001greedy}, that
boosting can be viewed as gradient descent in the space of functions. This fact
can be observed by Taylor expanding the empirical loss around \(
\widehat{\theta}_k \)
\begin{align}
   \label{eq:empirical-loss-taylor}
  L_n(\widehat{\theta}_k - \gamma_{k+1} \widehat{b}_{k+1}) - L_n(\widehat{\theta}_k) = - \gamma_{k + 1}
  \widehat{\mathbb{E}} _{ n }\left[ g _{\widehat{\theta } _{k} }(X;Y)
  ^\TT \widehat{b} _{k+1}(X) \right] + o(\gamma_{k+1}),
\end{align}
where 
\[
  g _{\widehat{\theta } _{k} }(x;y) := \nabla_\theta
  \ell(\widehat{\theta}_k(x);y).
\]
We will refer to 
\[
    \widehat{\mathbb{E}} _{ n }\left[ g _{\widehat{\theta } _{k} }(X;Y)
    ^\TT \widehat{b} _{k+1}(X) \right],
\]
as the \textit{correlation} between the direction and the gradient.

A boosting algorithm aims to choose a direction \(
\widehat{b}_{k+1}(x) \) and step size \( \gamma_{k+1} \) such that the empirical
loss decreases as the number of iterations \( k \) grows. In particular, a
sufficient condition for the loss to decrease is for the correlation between
the direction and the gradient to be non-negative, i.e.,  
\begin{equation}
  \label{eq:correlation-condition}
  \widehat{\mathbb{E}} _{ n }\left[ g _{\widehat{\theta } _{k} }(X;Y)
  ^\TT \widehat{b} _{k+1}(X) \right] \geq 0.
\end{equation}
Further, choosing a step size \( \gamma_{k+1} \) small enough ensures that the
right-hand side of \eqref{eq:empirical-loss-taylor} is negative resulting in
the empirical loss decreasing. 

Note that the condition in \eqref{eq:correlation-condition} is not necessary,
since higher-order terms in the Taylor expansion may be negative and result in
the loss decreasing even when the condition does not hold. However, if the loss
is convex w.r.t.~the first argument, then \eqref{eq:correlation-condition} is
also necessary. 

We summarize these results in the following proposition.
\begin{proposition}
  \label{prop: loss improvement}
  Assume \( \ell(\theta; y) \) is differentiable w.r.t.~the first argument. Then
  a sufficient condition for the empirical loss to decrease in each iteration \(
  k \) is that \eqref{eq:correlation-condition} holds,
  and that the step size \( \gamma_{k+1} \) is chosen sufficiently small (and
  positive). If in addition \( \ell (\theta ; y) \) is convex in \( \theta \), then the
  correlation condition is also necessary for the loss to improve.
\end{proposition}
\begin{proof}
  The first part follows immediately from the assumption of differentiability of
  \( \ell(\cdot\,; \,\cdot)
  \) and the second part follows from the convexity of \( \ell(\cdot\,;\, \cdot) \).
\end{proof}

Observe that the choice of direction \( \widehat{b}_{k+1}(x) \) and step size \(
\gamma_{k+1} \) is what distinguishes different boosting algorithms. 

If  \eqref{eq:correlation-condition} holds in each iteration \( k \) and
the step size \( \gamma_{k+1} \) is chosen sufficiently small, then by monotone
convergence, the empirical loss has a limit as the number of iterations \( k \to
\infty \). Although, the limit may not be finite. Further, unless additional
assumptions are made on the base learner or unit loss, e.g., convexity,
smoothness, boundedness the limit may not be optimal since the
algorithm may reach a local optima, stall if the step-sizes vanish too quickly
etc. The present paper does not focus on these assumptions and we refer to
e.g., \cite{grubb2011generalized} for a detailed discussion.

\subsection{Gradient boosting machines}
A natural choice of direction is the functional gradient itself:
\[
  \widehat{b}_{k+1}(x) = g _{\widehat{\theta } _{k} }(x, y).
\]
In this case the correlation condition holds trivially. However, this results in
overfitting, which consequently results in the statistical error in 
\eqref{eq:excess-risk-decomposition} increasing.

Instead, \cite{friedman2001greedy} propose the GBM, which determines a direction
\( b \) by approximating the gradients by minimizing the  \( L^2  \) objective 
\begin{align}
  \label{eq:gbm-direction}
  \widehat{b} _{k+1} &= \underset{b \in
   \mathcal{B}}{\operatorname{arg\,min}}~ \widehat{\mathbb{E}} _{ n }\left[ \left(
   g_{ \widehat{\theta} _{k} }(X, Y) - b(X) \right) ^\TT \left(
   g_{ \widehat{\theta} _{k} }(X, Y) - b(X) \right) \right],
\end{align}
and by restricting \( b \in \mathcal{B} \) to regularize the complexity of the
direction and thus avoiding overfitting. The allowed directions \( \mathcal{B}
\) typically consist of simple functions, e.g., shallow regression trees
acting as additional regularization.

Observe that the objective in  \eqref{eq:gbm-direction} is equivalent to the
following,
\begin{align}
   \label{eq:gbm-direction-raw}
   \widehat{b} _{k+1} = \underset{b \in
   \mathcal{B}}{\operatorname{arg\,min}}~  \widehat{\mathbb{E}} _{ n }\left[ 
    -g _{ \widehat{\theta} _{k} }(X, Y)
   ^\TT b(X) \right] + \frac{1}{2} \widehat{\mathbb{E}} 
   _{ n }\left[ b(X) ^\TT b(X)
   \right].
\end{align}
Consequently, the objective proposed by \cite{friedman2001greedy} is equivalent
to maximizing the correlation between the direction and the gradient, while
simultaneously penalizing the \( L ^{2} \) magnitude of the direction,
emphasizing the direction rather than the magnitude of the direction. 

Finally, the step size \( \gamma_{k+1} \) is typically determined by a line
search procedure, for instance by choosing \( \gamma_{k+1} \) as 
\[
  \gamma_{k+1} = \underset{\gamma \in \mathbb{R}_+}{\operatorname{arg\,min}}\;
  L_n(\widehat{\theta}_k - \gamma \widehat{b}_{k+1}).
\]

The GBM procedure is summarized in Algorithm~\ref{alg:gbm}.

\begin{algorithm}[H]
\caption{GBM with unit loss $\ell(\theta; y)$}
\label{alg:gbm}

\begin{algorithmic}[1]
\State \textbf{Initialize:} Let
\begin{itemize}
  \item $(y_i, x_i)_{i=1}^n$ be an i.i.d.~sample,
  \item $\ell(\theta; y)$ be the unit loss, where $\theta \in \mathbb{R}^d$,
  \item $b(x; \nu)$ be a base learner with parameters $\nu \in \mathbb{V}$,
  \item $\kappa$ be the number of boosting steps to be used,
  \item $\widehat{\theta}_0(x) = \arg\min_{\theta} \sum_{i=1}^n \ell(\theta; y_i)$.
\end{itemize}
\For{$k = 0, \ldots, \kappa$}
  \State (i) \textbf{Compute:}
  \[
    g_{i,k} = \nabla_{\theta}\,\ell(\widehat{\theta}_{k}(x_i); y_i), 
  \]
  \State (ii) \textbf{Approximate:} Fit base learner(s)

  \[
    \widehat \nu _{k +  1} = \underset{ \nu \in \mathbb{V}}{\operatorname{arg \,
    min }}  \sum_{i=1}^{n} \left( g_{i, k} - b(x_i; \nu) \right)^\TT\left(
      g_{i, k } - b(x_i; \nu) \right),
  \]
  \hspace{5mm} and set $\widehat{{b}}_{k + 1}(x) := b(x; \widehat \nu _{k +  1} )$,
  \vspace{0.5em}
  \State (iii) \textbf{Line search:}
  \[
    \gamma_{k+1} = \underset{\gamma \in \mathbb{R}_+}{\operatorname{arg\,min}}\;
    L_n\!\left(\widehat{\theta}_k - \gamma\,\widehat{b}_{k+1}\right),
  \]
  \vspace{0.5em}
  \State (iv) \textbf{Update:}
  \[
	 \widehat{{\theta}}_{k + 1}(x) :=~ \widehat{{\theta}}_k(x) - \gamma_{k + 1}
   \widehat{{b}}_{k + 1}(x).
  \]
\EndFor
\State \textbf{End. Output:} $\widehat{\theta}_\kappa(x)$
\end{algorithmic}
\end{algorithm}

\subsection{Transformed gradient boosting machines}
\label{sec:tgb}

Generalizing the ideas in the previous section, we can instead consider
approximating the direction of the transformed gradient \( H(x, y) g _{\theta
}(x, y) \), for some positive definite transformation \( H(x, y) \). This is 
motivated by the fact that if we choose \( \widehat{b} _{k+1}(x) =
  H(x, y)g _{\widehat{\theta }_{k}}(x;y) \)  condition  
\eqref{eq:correlation-condition} holds for any positive definite transformation
\( H(x, y) \), i.e.,
\[
  \widehat{\mathbb{E}} _{ n }\left[ g _{\widehat{\theta } _{k} }(X;Y)
  ^\TT H(X, Y) g _{\widehat{\theta } _{k} }(X;Y) \right] \geq 0.
\]

Similarly to above, to avoid overfitting, we instead choose a direction that
approximates the transformed gradient by optimizing the following weighted \(
L^2 \) loss
\begin{align}
  \label{eq:tgb-direction}
  \widehat{b} _{k+1} &= \underset{b \in
   \mathcal{B}}{\operatorname{arg\,min}}~ \widehat{\mathbb{E}} _{ n }\left[ \left(
   H(X, Y) g _{ \widehat{\theta} _{k} }(X; Y) - b(X) \right) ^\TT W(X,Y) \left(
   H(X, Y) g _{ \widehat{\theta} _{k} }(X; Y) - b(X) \right) \right] \nonumber \\ 
   &=
   \underset{b \in \mathcal{B}}{\operatorname{arg\,min}}~ 
   \frac{1}{n}\sum_{i=1}^{n} \left( H(x_i, y_i) g _{ \widehat{\theta} _{k}
   }(x_i; y_i) -
   b(x_i) \right) ^\TT W(x_i,y_i) \left( H(x_i, y_i) g _{ \widehat{\theta} _{k}
   }(x_i; y_i)
   - b(x_i)
   \right),
\end{align}
where the transformation \( H(x, y) \)  and the weight
\( W(x, y) \) are positive definite and positive semi-definite \( d \times d \)
matrices respectively. The weights are included to allow for more generality,
and as will be discussed in Section~\ref{sec:tgb-trees}, also required for
tree-based base learners.

We refer to this procedure as transformed gradient boosting (TGB). Note that we
may allow for both the transformation \( H(x, y) \) and the weight \( W(x, y) \)
to vary over iterations \( k \) as well as depend on \(
\widehat{\theta} _{k} \), but for ease of exposition we suppress \( k \) in the
notation. 

Note that the TGB includes GBM, NgBoost, and XGBoost as special cases: If we
choose \( H(x, y) = I \) and \( W(x, y) = I \), then the TGB reduces to the GBM
procedure. If we choose \( H(x, y) \) as the Hessian of the unit loss and \(
W(x, y) = H(x, y)^{-1} \), then the TGB procedure reduces to XGBoost. If we
choose \( H(x, y) \) as the expected Fisher information matrix and \( W(x, y) =
I \), then the TGB procedure reduces to NgBoost, which will be clear in
Section~\ref{sec:tgb-trees}.

Furthermore note that, if the weights are chosen as \( W(x, y) = H(x, y)^{-1}
\), then we have a geometric interpretation of the TGB method. In this case,
boosting corresponds to performing gradient descent on a smooth manifold with
metric given by \( H(x, y) \).  This can be seen by expanding the parentheses in
\eqref{eq:tgb-direction} and noting that the first term does not depend on \( b
\) and therefore, the objective in  \eqref{eq:tgb-direction} can be
expressed as
\begin{align}
  \label{eq:tgb-direction-geometric}
  \widehat{b} _{k+1} &= \underset{b \in
   \mathcal{B}}{\operatorname{arg\,min}}~  \widehat{\mathbb{E}} _{ n }\left[
 -g _{ \widehat{\theta} _{k} }(X; Y) ^\TT b(X) \right] 
   + \frac{1}{2} \widehat{\mathbb{E}}_{ n }\left[ b(X) ^\TT H(X, Y) b(X)
   \right].
\end{align}
In the objective above, distances are measured using the metric \( H(x, y) \),
which is the motivation for several descent methods, e.g., natural gradient
descent \citep{amari1998natural} which will be discussed in
Section~\ref{sec:natural-gradient-boosting}.

Continuing, similarly to GBMs, the step size \( \gamma_{k+1} \) is typically
determined by a line search procedure.

The TGB procedure is summarized in Algorithm~\ref{alg:tgb}.

Furthermore, in the discussions above, we have assumed that  $\theta \in
\mathbb{R}^d, d > 1$. In Section~\ref{sec:tgb-multi-parameter} we return to how to fit a base learner in this situation.

\begin{algorithm}[H]
\caption{Transformed gradient boosting with unit loss $\ell(\theta; y)$}
\label{alg:tgb}

\begin{algorithmic}[1]
\State \textbf{Initialize:} Let
\begin{itemize}
  \item $(y_i, x_i)_{i=1}^n$ be an i.i.d.~sample,
  \item $\ell(\theta; y)$ be the unit loss, where $\theta \in \mathbb{R}^d$,
  \item $b(x; \nu)$ be a base learner with parameters $\nu \in \mathbb{V}$,
  \item $\kappa$ be the number of boosting steps to be used,
  \item \( H(x,y; k) \) a positive definite \( d \times d
    \) matrix 
   \item \( W(x,y; k) \) a positive semi-definite \( d \times d \) matrix,
  \item $\widehat{\theta}_0(x) = \arg\min_{\theta} \sum_{i=1}^n \ell(\theta; y_i)$.
\end{itemize}
\For{$k = 0, \ldots, \kappa$}
  \State (i) \textbf{Compute:} for each $i = 1,\ldots,n$,
  \begin{align*}
    g_{i,k} &= \nabla_{\theta}\,\ell(\widehat{\theta}_{k}(x_i); y_i)\\
    H_{i, k} &= H(x_i, y_i; k)\\
    W_{i, k} &= W(x_i, y_i; k) 
  \end{align*}
  \State (ii) \textbf{Approximate:} Fit base learner(s)
  \[
    \widehat \nu _{k+1}= \underset{ \nu \in \mathbb{V}}{\operatorname{arg \, min }}
    \sum_{i=1}^{n} \left( H_{i,k}g _{i, k} - b(x_i; \nu ) \right)^\TT
    W_{i, k} \left( H_{i,k}g _{i, k} - b(x_i; \nu ) \right),
  \]
  \hspace{5mm} and set $\widehat{b}_{k+1}(x) := b(x;\,\widehat{\nu}_{k+1})$,

  \vspace{0.5em}
  \State (iii) \textbf{Line search:}
  \[
    \gamma_{k+1} = \underset{\gamma \in \mathbb{R}_+}{\operatorname{arg\,min}}\;
    L_n\!\left(\widehat{\theta}_k - \gamma\,\widehat{b}_{k+1}\right),
  \]
  \vspace{0.5em}
  \State (iv) \textbf{Update:}
  \[
	 \widehat{{\theta}}_{k + 1}(x) :=~ \widehat{{\theta}}_k(x) - \gamma_{k + 1}
   \widehat{{b}}_{k + 1}(x).
  \]
\EndFor
\State \textbf{End. Output:} $\widehat{\theta}_\kappa(x)$
\end{algorithmic}
\end{algorithm}

\section{Regression trees}
\label{sec:tgb-trees}

A regression tree $b(x; \nu)$ with $m$ leaves, defined in terms of the
parameters $\nu = ( \left\{ c_j \right \}, \left\{ \mathbb{A}_j \right\} )$, is
a piecewise constant function of the form 
\[
  b(x; \nu) := \sum_{j=1}^{m} c_j \mathbf{1}_{\mathbb{A}_j}(x),
\]
where $c_j \in \mathbb{R}^d$ are the leaf values and $\left\{ \mathbb{A}_{j}
\right\}$ defines a partition of the space $\mathbb{X}$, i.e., $ \mathbb{A}_j
\cap \mathbb{A}_k = \emptyset$ for all $j \neq k$ and $\cup _{j=1} ^m
\mathbb{A}_j = \mathbb{X}$. For more details on regression trees and how to fit
these, see e.g. \cite{hastie2009elements}. 

If we fit a regression tree according to the weighted
regression objective in  \eqref{eq:tgb-direction}, the following holds.
\begin{proposition}
  \label{prop:weighted-regression-leaf-values}
  Let $(y_i, x_i) _{i=1}^n $ be i.i.d samples and $b(x; \widehat{\nu })$ be a
  regression tree fitted according to the weighted regression objective in
  \eqref{eq:tgb-direction}, where $W(x,y)$ is a positive semi-definite \( d
  \times d
   \) matrix and
  $H(x,y)$ is a positive definite $d \times d$ matrix if $d>1$, and positive scalars if $d=1$. Let
  $\nu  = ( \left\{ c_j  \right\}, \left\{ \mathbb{A}_j\right\} )$ be leaf
  values and regions, respectively, and denote $g_i := g _{ \widehat{\theta}
  _{k} }(x_i; y_i), H_i := H(x_i, y_i)$, and $W_i := W(x_i, y_i)$. The leaf
  values $\widehat c_j$ for a regression tree optimized by the objective in \eqref{eq:tgb-direction}
  can then be expressed according to 
  \[
    \widehat c_j = \left( \sum_{i : x_i \in \widehat{\mathbb{A}}_j} W_i \right)^{-1} 
    \left( \sum_{i : x_i\in \widehat{\mathbb{A}}_j} W_i H_i g_i \right).
  \]
  Here the inverse is the pseudo-inverse if \( \sum_{i: x_i \in \widehat{\mathbb{A}}_{j}}
  W_i \) is not invertible.
\end{proposition}
\begin{proof}
  The results follow from the definition of the regression tree and the weighted
  regression objective in \eqref{eq:tgb-direction}.
\end{proof}
For regression trees with leaf values estimated according to
Proposition~\ref{prop:weighted-regression-leaf-values}, the correlation
can be explicitly expressed as 
\begin{align}
  \label{eq:tree-correlation}
  \widehat{\mathbb{E}} _{ n }\left[ g _{\widehat{\theta } _{k}}(X;Y)^\TT \widehat{b}(X) \right] =
  \frac{1}{n} \sum_{j=1}^m \left( \sum_{i : x_i \in \widehat{\mathbb{A}}_j} g_i
  \right)^\TT \left( \sum_{i : x_i \in \widehat{\mathbb{A}}_j} W_i \right)^{-1} \left(
  \sum_{i : x_i \in \widehat{\mathbb{A}}_j} W_i H_i g_i \right).
\end{align}
As a result, the sign of the correlation depends on the transformation 
\( H(x,y) \), weight \( W(x,y) \) and the specific sample \( \left\{ g_i
\right\}_{i=1} ^{n} \). The following results provide a robust condition on the
choice of transformations and weights that ensures that the correlation is
non-negative for all samples and all partitions.
\begin{proposition}
  \label{prop:weight-matrix-condition}
  Suppose that the leaf values of the regression tree are estimated as in
  Proposition~\ref{prop:weighted-regression-leaf-values}. Further, let $W_i :=
  W(x_i,y_i)$ and $H_i := H(x_i,y_i)$
  be the weight and transformation matrices respectively, and let $g_i :=
  \nabla_\theta \ell(\theta(x_i); y_i)$ denote the functional gradient. Then,
  the correlation in  \eqref{eq:tree-correlation} is non-negative for all samples \(
  \left\{ g_i  \right\} _{i=1}^n  \) and all partitions \( \left\{ \mathbb{A}_j
  \right\} _{j=1}^m  \) if and only if
  \[
    W_i H_i = M \quad \text{for all } i=1, \dots, n,
  \]
  where $M$ is a \( d \times d\) constant matrix that fulfills the following
  conditions 
  \begin{itemize}
    \item \( M \) is positive semi-definite, and
    \item \( M \) commutes with \( W_i \) for all \( i = 1, \dots , n \). 
  \end{itemize}
  
\end{proposition}
\begin{proof}
  The strategy of the proof is to show that the correlation contributed by each
  leaf is non-negative for all samples if and only if the condition in the
  proposition holds for each leaf individually, with individual constant
  matrices \( M_k \). Further, since the partitions are arbitrary, \( M_k \)
  must be the same across leaves, which concludes the proof.

  Denote \( H_i := H(x_i, y_i) \) and \( W_i := W(x_i, y_i) \). First we
  consider a single leaf. Assume that there are $n$ arbitrary data points \(
  \left\{ g_i \right\} _{i=1}^{n} \) in the leaf. Further, let $H_i, W_i$ be the
  transformation and weight matrices for the data point $i$ in the leaf. Then,
  the correlation that the leaf contributes to the overall correlation is given
  by
  \[
    \left( \sum_{i=1}^{n} g_i \right) ^{\mathsf{T}} \left( \sum_{i=1}^{n} W_i
    \right)^{-1} \left( \sum_{i=1}^{n} W_i H_i g_i \right).
  \]
  Since, the data points are arbitrary, we can choose the data points in the
  following way. Let \( i \neq j \) and set \( g_i = u + \epsilon v \) and \(
  g_j = -u + \epsilon v \), where \(
  u, v \) are arbitrary vectors and \( \epsilon \) is some number.
  Further, let \( g_k = 0 \) for all \( k \neq i \) and \( k \neq j  \). Then,
  the correlation that the leaf contributes to the overall correlation is given
  by 
  \[
    2 \epsilon v ^\TT \left( \sum_{i=1}^{n} W_i \right)^{-1} \left( \epsilon
    (W_i H_i +
    W_j  H_j ) v + (W_i H_i - W_j  H_j) u \right).
  \]
  Since the second term is linear in \( \epsilon \) and dominates for small enough \( \epsilon  \),
  it holds that, since \( u, v \) are arbitrary, the correlation is non-negative for all \(
  u, v \) and \( \epsilon \) if and only if \( W_i H_i = W_j  H_j \). Thus,
  since \( i,j  \) are arbitrary, it holds for all \( i \) and \( j \) and
  consequently \( W_i H_i = M\) for all \( i=1, \dots, n\) in the leaf. For the
  correlation within the leaf to be non-negative for all \( u, v \) and \(
  \epsilon \), it must hold that \( M \) is positive semi-definite constant
  matrix and that it
  commutes with all \( W_i \) for \( i=1, \dots, n \).

  Next, to avoid an adversarial choice across leaves for some partition \( 
  \left\{ \mathbb{A}_j \right\} _{j=1}^m  \) that results in a negative
  correlation, it must hold that for each leaf \( k  \) that the data points in
  the leaf satisfy \( W_i H_i = M_k \) for all \( i \) in the leaf, where \( M_k \)
  is a positive semi-definite constant matrix and commutes with all \( W_i \) in the
  leaf.

  Finally, since the partition \( \left\{ \mathbb{A}_j \right\} _{j=1}^m  \) is
  arbitrary, it must hold that 
  \[
    M_k = M \quad \text{for all } k=1, \dots, m,
  \]
  where \( M \) is some positive semi-definite matrix which commutes with all \(
  W_i\).
\end{proof}
Proposition~\ref{prop:weight-matrix-condition} provides a robust condition on
the choice of transformation and weight matrices that ensures that the
correlation is non-negative for all data points and all partitions. That is,
regardless of the algorithm's behavior, the
correlation condition always holds and thus, the empirical loss is
non-increasing in each iteration. 

However, there may be other choices of transformations \( H \) and weights \( W
\) that result in a non-negative correlation for a particular choice of data and
partition.

Further, if the estimators are scalar-valued, i.e., \( d = 1 \), then the
condition in Proposition~\ref{prop:weight-matrix-condition} simplifies to the
following.

\begin{corollary}
  \label{cor:weight-matrix-condition-scalar}
  Let \( d = 1 \), that is, the estimators are scalar-valued and denote \( W_i :=
  W(x_i, y_i), H_i := H(x_i, y_i) \) and \( g_i := \nabla \ell (\widehat{\theta
  }(x_i); y_i) \).
  The correlation in  \eqref{eq:tree-correlation} is non-negative for
  all \( \left\{ g_i \right\}
  _{i=1}^n  \) if and only if
  \[
    W_i = c\,H_i ^{-1}, \quad \text{for all } i=1, \dots, n,
  \]
  where \( c \) is any positive constant.
\end{corollary}
\begin{proof}
  If \( W_i = 0  \) we can disregard the corresponding data point, we can assume that \(W_i > 0 \), further the transformation is positive \( H(x,y) > 0 \). The proof follows immediately from
  Proposition~\ref{prop:weight-matrix-condition} and the fact that
  $H(x,y)$ and $W(x,y)$ are positive.
\end{proof}

A situation when the conditions in
Proposition~\ref{prop:weight-matrix-condition} are satisfied is when the weight
matrix is the inverse of the transformation matrix, i.e., \( W(x,y) =
H(x,y)^{-1} \), in this case \( M = I \) and the following result holds.
\begin{proposition}
  Let \(  (x_i, y_i) ^{n} _{i=1} \) be i.i.d.~samples and \(
  \widehat{b}(x) := b(x; \widehat{\nu}) \) be a regression tree fitted according to the weighted
  regression objective in  \eqref{eq:tgb-direction},  with parameters \(
  \widehat{\nu}= (
  \left\{ \widehat{c}_j  \right\}, \left\{ \widehat{\mathbb{A}}_j\right\} ) \).  Let
  \( H_i := H(x_i,y_i) \) be a positive definite $d \times d$ matrix if $d>1$, and
  non-negative scalar if $d=1$ and \( W_i=H_i ^{-1} \). Then, equality
  holds in \eqref{eq:tree-correlation} if and only if 
  \[
    \widehat{c}_j = 0 \quad \text{for all } j=1, \dots, m.
  \]
\end{proposition}
\begin{proof}
  The proof follows immediately from the
  Proposition~\ref{prop:weighted-regression-leaf-values} and the fact that
  $H(x,y)$ and $W(x,y)$ are positive definite.
\end{proof}
\begin{remark}
  Unless there is at least one covariate that is able to partition each sample
  into its own partition, i.e., \( n \) partitions, the result above does not
  imply that the functional gradient is zero for all data points. For instance,
  if all covariates are categorical (which are not able to partition each
  sample into its own partition), then the regression tree can have leaf values
  equal to zero, while the functional gradient is non-zero. More precisely, the
  result above implies that the sample average of the functional gradient is
  zero, i.e., \( \sum_{\mathbb{A}_{j}}^{} g_i = 0 \), for all partitions \(
  \left\{ \mathbb{A}_j \right\} \) of the covariate space that are available for
  the algorithm. This effect also holds with continuous covariates if we use e.g., minimal
  leaf sample size restrictions, which is common in practice.
\end{remark}

Further, we can lower bound the correlation in the following way. 
\begin{proposition}
  \label{prop:correlation-lower-bound}
  Let \(  (x_i, y_i) ^{n} _{i=1} \) be i.i.d.~samples and \(
  \widehat{b}(x) := b(x; \widehat{\nu}) \) be a regression tree fitted according to the weighted
  regression objective in  \eqref{eq:tgb-direction} given that there is
  at least \( 1 \) continuous covariate \( x_i ^{(j)} \in \mathbb{R} \). Let
  \( H(x,y) \) be a positive definite $d \times d$ matrix if $d>1$, and
  non-negative scalar if $d=1$ and \( W(x,y)=H(x,y) ^{-1} \). It then holds that the
  correlation in  \eqref{eq:tree-correlation} can be bounded from below
  according to
  \[
    \widehat{\mathbb{E}} _{ n }\left[ 
    g _{\widehat{\theta } _{k}}(X;Y)^\TT \widehat{b}(X) \right] \geq
      m\frac{\lambda _{\text{max}} ^{-1}}{2n}
    \widehat{\mathbb{E}} _{ n }\left[ 
    g _{\widehat{\theta } _{k}}(X;Y)^\TT g _{\widehat{\theta } _{k}}(X;Y)
     \right],
  \]
  where \( m \) is the number of leaves in the regression tree and \( \lambda
  _{\text{max}} \) is the largest eigenvalue of \( \sum_{i=1}^{n} H(x_i, y_i)
  \).
\end{proposition}
\begin{proof}
  First, consider a single split tree, a stump, where we use \( n \) data points
  to determine the optimal split. Denote the aggregate sum \( G_m  :=
  \sum_{i=1}^{m } g_i \) with \( G_0 = 0 \) and \( \overline{H}_m =
  \sum_{i=1}^{m} H_i\) and
  \( \overline{H} _{0} = 0 \). 

  The optimal split is chosen as the optimum
  over all covariates, w.l.o.g., assume that the samples are ordered according
  to the continuous covariate \( x_i ^{(j)} \) considered.  The optimal split
  point is determined by maximizing the correlation, which for the case \(
  W(x,y) = H(x,y) ^{-1} \) simplifies to maximizing
  \[
    G_m ^\TT \overline{H} _{m} ^{-1} G_m + \left( G_n - G_m \right) ^\TT \left(
    \overline{H} _{n} - \overline{H} _{m} \right) ^{-1} \left( G_n - G_m \right),
  \]
  where \( m=1,\dots, n \).
  Since, \( m \) is chosen to maximize the correlation, it holds that 
  \[
    n \widehat{\mathbb{E} }_{ n }\left[ 
    g _{\widehat{\theta } _{k}}(X;Y)^\TT \widehat{b}(X)
    \right] \geq 
    G_m ^\TT \overline{H} _{m} ^{-1} G_m + \left( G_n - G_m \right) ^\TT \left(
    \overline{H} _{n} - \overline{H} _{m} \right) ^{-1} \left( G_n - G_m \right),
  \]
  for all \( m=1,\dots, n \). In particular, 
  \[
    n\widehat{\mathbb{E} }_{ n }\left[ 
    g _{\widehat{\theta } _{k}}(X;Y)^\TT \widehat{b}(X)
    \right] \geq \frac{1}{n} \sum_{i=1}^{n} \left( G_i ^\TT \overline{H} _{i}
    ^{-1} G_i +
    \left( G_n - G_i \right)^{\TT} \left( \overline{H} _{n} - \overline{H} _{i}
    \right) ^{-1} \left( G_n - G_i
     \right)\right).
  \]
  Further note that, since \( H_i \) are positive
  definite, it holds that \( \overline{H}_1 \preceq \dots \preceq \overline{H}_n
  \preceq \lambda _{\text{max}} I \), where ``$\preceq$'' denotes the positive
  semi-definite order and \( \lambda _{\text{max}} \) is the largest
  eigenvalue of \( \overline{H}_{n} \). Therefore, it holds that \( \overline{H}
  _{m}
  ^{-1} \succeq \lambda _{\text{max}} ^{-1} I \) and \( \left( \overline{H} _{n} -
  \overline{H} _{m} \right) ^{-1} \succeq \lambda _{\text{max}} ^{-1} I \). Thus,
  it holds that 
  \begin{align*}
    &\frac{1}{n} \sum_{i=1}^{n} \left( G_i ^\TT \overline{H} _{i} ^{-1} G_i +
    \left( G_n - G_i \right)^{\TT} \left( \overline{H} _{n} - \overline{H} _{i}
    \right) ^{-1} \left( G_n - G_i
     \right)\right) \\
     &\geq \frac{\lambda _{\text{max}} ^{-1}}{n} \sum_{i=1}^{n} \left( G_i
     ^\TT G_i + (G_n - G_i) ^\TT (G_n - G_i) \right).
  \end{align*}
  Next, it holds that  
  \begin{align*}
    &\widehat{\mathbb{E} }_{ n }\left[  
    g _{\widehat{\theta } _{k}}(X;Y)^\TT g _{\widehat{\theta } _{k}}(X,Y)
     \right] = \frac{1}{n} \sum_{i=1}^{n} g_i ^\TT g_i =  
    \frac{1}{n}
     \sum_{i=1}^{n} \left( G_i - G_{i-1} \right) ^\TT \left( G_i -
     G_{i-1}\right)  \\
     &\leq \frac{2}{n} \sum_{i=1}^{n} \left( G_i ^\TT G_i +
     G_{i-1} ^\TT G_{i-1} \right) \leq \frac{4}{n} \sum_{i=1}^{n} G_i ^\TT G_i.
  \end{align*}
  Continuing, since \( g_i = (G_n-G _{i-1}) - (G_n - G_i)\), similar
  calculations yield that 
  \[
    \widehat{\mathbb{E} }_{ n }\left[  
    g _{\widehat{\theta } _{k}}(X;Y)^\TT g _{\widehat{\theta } _{k}}(X;Y)
     \right] \leq \frac{4}{n} \sum_{i=1}^{n} (G_n - G_i) ^\TT (G_n - G_i).
  \]
  Thus, it holds that
  \[
    \frac{1}{n} \sum_{i=1}^{n} \left( G_i ^\TT G_i + (G_n - G_i) ^\TT (G_n -
    G_i) \right) \geq \frac{1}{2}
    \widehat{\mathbb{E} }_{ n }\left[  
    g _{\widehat{\theta } _{k}}(X;Y)^\TT g _{\widehat{\theta } _{k}}(X;Y)
     \right].
  \]
  Therefore, for a single split tree, it holds that 
  \[
     \widehat{\mathbb{E} }_{ n }\left[ 
    g _{\widehat{\theta } _{k}}(X;Y)^\TT \widehat{b}(X)
    \right] \geq 2\frac{\lambda
     _{\text{max}} ^{-1}}{4n}
    \widehat{\mathbb{E} }_{ n }\left[  
    g _{\widehat{\theta } _{k}}(X;Y)^\TT g _{\widehat{\theta } _{k}}(X;Y)
     \right].
  \]
  Above, we have considered a single split, which produces \( 2 \) leaves.
  However, since the splitting is recursive, for each split, we attain a factor
  of 
  \[
    2\frac{\widetilde{\lambda}
     _{\text{max}} ^{-1}}{4 \widetilde{n}}
    \widehat{\mathbb{E} }_{ \widetilde{n} }\left[  
    g _{\widehat{\theta } _{k}}(X;Y)^\TT g _{\widehat{\theta } _{k}}(X;Y)
     \right],
  \]
  where \( \widetilde{n} \) is the number of samples in the split considered,
  \( \widetilde{\lambda} _{\text{max}} \) is the largest eigenvalue of \(
  \sum_{i=1}^{\widetilde{n}} H(x_i, y_i) \) in the split considered and \(
  \widehat{\mathbb{E}} _{ \widetilde{n} }\) corresponds to empirical expectation w.r.t.\
  to the samples considered in the split. Since \( \widetilde{n} \leq n \) and
  \( \widetilde{\lambda} _{\text{max}} \leq \lambda
  _{\text{max}} \), it holds that
  \[
        \frac{\widetilde{\lambda}
     _{\text{max}} ^{-1}}{2 \widetilde{n}} \ge \frac{\lambda
     _{\text{max}} ^{-1}}{2 n}.
  \]
  Thus, for a tree with \( m \) leaves, it holds that the correlation can be
  lower bounded according to 
  \begin{align*}
     \widehat{\mathbb{E} }_{ n }\left[ 
    g _{\widehat{\theta } _{k}}(X;Y)^\TT \widehat{b}(X)
    \right] &\geq  \frac{\lambda
     _{\text{max}} ^{-1}}{2n} 
     \sum_{j=1}^{m} \widehat{\mathbb{E} }_{ n _{j} }\left[  
    g _{\widehat{\theta } _{k}}(X;Y)^\TT g _{\widehat{\theta } _{k}}(X;Y)
     \right]\\
      &\ge
      m \frac{\lambda
     _{\text{max}} ^{-1}}{2n}
    \widehat{\mathbb{E} }_{ n }\left[  
    g _{\widehat{\theta } _{k}}(X;Y)^\TT g _{\widehat{\theta } _{k}}(X;Y)
     \right],
   \end{align*}
    where the last inequality follows from the fact that $\widehat{\mathbb{E} }_{ n _{j} }[\cdot] \ge \widehat{\mathbb{E} }_{ n }[\cdot]$.
\end{proof}
\begin{remark}
  The proposition and proof above generalizes to any partitioning
  procedure of the covariate space that allows each sample to be in its own
  partition.
\end{remark}
\begin{remark}
  The lower bound in Proposition~\ref{prop:correlation-lower-bound} is
  a worst-case lower bound, which holds for any data \( \left\{ g_i \right\}
  _{i=1}^n  \) and any partition \( \left\{ \mathbb{A}_j \right\} _{j=1}^m  \).
  However, for certain data and partitions, the correlation can be much higher.
  In particular, this provides us with an idea of how fast the
  in-sample loss can decrease in each iteration. Furthermore, the result above
  provides us with an interpretation of the effect of \( H \).
\end{remark}
Proposition~\ref{prop:correlation-lower-bound} is the edge
condition discussed in \cite{grubb2011generalized}. That is, the correlation
between our update direction and our base learner is bounded from below by a positive
constant.  

However, unless there is a covariate that allows each sample to be in its own
partition, there is no guarantee that there exists an edge for each boosting
iteration. In contrast, if such a covariate exists, since the number of leaves \(
m \) is a hyper-parameter, it can depend on the number of samples \( n \). Thus, the edge can be made to be any value in \( (0, 1] \) by adjusting \( m \)
(at the cost of overfitting).

These results indicate that for regression trees as base learners, the choice of
transformation weight matrix is crucial to ensure that 
\eqref{eq:correlation-condition} holds to ascertain that the empirical loss
decreases in each iteration. However, we reiterate, that there also needs to
be a suitable step size \( \gamma_{k+1} \) to ensure that the empirical loss
decreases indefinitely in each iteration, which is a separate issue that depends
on the specific unit loss. By adding assumptions about the unit loss, e.g.,
convexity, smoothness, and boundedness, Proposition~\ref{prop:weight-matrix-condition} is sufficient to ensure that the
optimization error tends to zero as the number of boosting iterations tends to
infinity.

\section{TGB and Multi-parameter boosting}
\label{sec:tgb-multi-parameter}

In the discussions above we have suppressed the precise details on how to
fit base learners when \( \theta \in \mathbb{R} ^{d}, \, d > 1 \).
In practice, each parameter dimension should be estimated
independently to account for differences in data dependencies. For instance,
varying function complexity across $d$ implies differing number of boosting iterations,
and differing covariate dependencies in the dimension-specific base learners.

Fortunately, this situation is covered by the general TGB framework. In particular, when the
weight matrix \( W(x,y) \) is diagonal, the objective in
 \eqref{eq:tgb-direction} simplifies to
\begin{align}
  \label{eq:tgb-direction-diagonal}
  \operatorname*{min}_{b \in \mathcal{B}} 
  \sum_{j=1}^d \frac{1}{n} \sum_{i=1}^n  w _{j j }(x_i, y_i) 
  \left( H ^{(j)}(x_i, y_i) ^{\mathsf{T}} g_{ \widehat{\theta} _{k} }(x_i, y_i) -
  b^{(j)}(x_i) \right)^2,
\end{align}
where \( w _{j j } (x, y) \) are the diagonal entries of \( W(x,y) \)
and \( H ^{(j)}(x_i,y_i) \) is the \( j \)th row of \( H(x_i, y_i) \). From the
objective in  \eqref{eq:tgb-direction-diagonal} it is clear that each
dimension can be optimized separately, therefore, each dimension can be
estimated separately. When \( w _{jj}(x_i,y_i)= 0 \) for all \(
i=1, \dots ,n  \) for a particular iteration, we do not update the corresponding dimensions
for that iteration. 

The update direction for dimension \( j \) is thus determined by 
\[
  \widehat{b}_{k+1} ^{(j)}  = \operatorname*{arg\,min}_{b \in \mathcal{B}} 
  \frac{1}{n} \sum_{i=1}^n  w _{j j }(x_i, y_i) 
  \left( H ^{(j)}{}(x_i, y_i) ^{\mathsf{T}}  g _{ \widehat{\theta} _{k} }(x_i, y_i)-
  b^{(j)}(x_i) \right)^2.
\]
Furthermore, when estimating each parameter dimension separately, there are
several proposed alternatives for how to perform boosting updates, e.g.,
\begin{enumerate}[$(i)$]
	\item update all dimensions based on the previous last joint update,
	\item update dimensions cyclically,
	\item update dimensions in a random order,
	\item update only the most influential dimension in each iteration.
\end{enumerate}
These differences are essentially determined by the choice of weight matrix
\( W(x,y) \) in the TGB framework and more precisely, which entries \( w _{jj
}(x,y) \) that are non-zero. For instance, \((i)\) corresponds to using a diagonal
weight matrix \( W \) with all of its diagonal entries being non-zero. The 
cyclical procedures \( (ii) \), treated in e.g.~the CGBM procedure
\citep{delong2024cyclic}, correspond to cycling the diagonal entries of the weight
matrix \( W \) in each iteration as well as updating \( W \) after estimating \(
b _{j}\). That is, if we assume that the parameter
dimension is \( d \)-dimensional, then in iteration \( k + j
\), \( j=1,\dots, d \), the weight matrix \( W \) is zero in all of its entries
except for the \( w _{j j} \) entry, i.e., 
\[
\underbrace{
\begin{bmatrix}
  w_{11, k+1} & 0 & \cdots & 0 \\
  0 & 0 & \cdots & 0 \\
  \vdots & \vdots & \ddots & \vdots \\
  0 & 0 & \cdots & 0
\end{bmatrix}}_{k+1}
\;\longrightarrow\;
\underbrace{
\begin{bmatrix}
  0 & 0 & \cdots & 0 \\
  0 & w_{22, k+2} & \cdots & 0 \\
  \vdots & \vdots & \ddots & \vdots \\
  0 & 0 & \cdots & 0
\end{bmatrix}}_{k+2}
\;\longrightarrow\;\cdots\;\longrightarrow\;
\underbrace{
\begin{bmatrix}
  0 & 0 & \cdots & 0 \\
  0 & 0 & \cdots & 0 \\
  \vdots & \vdots & \ddots & \vdots \\
  0 & 0 & \cdots & w_{dd, k+d}
\end{bmatrix}}_{k+d}.
\]
Here, we have added the subscript \( k \) to the diagonal entries of
\( W \) to indicate that the weight matrix can change in each iteration as each
dimension is updated.

For further discussion on how to update the parameter dimensions in
multi-parameter boosting, we refer to the discussion in
e.g.~\cite{delong2024cyclic}.

%
%
%

Above, we consider general base-learners, however, for regression trees as base
learners the results in Section~\ref{sec:tgb-trees} still apply. That is,
although the matrix \( W \) is diagonal, it should be consistent with the
transformation matrix \( H \) in the sense of
Proposition~\ref{prop:weight-matrix-condition} to ensure that the correlation
condition holds. 

However, since \( W \) is diagonal, unless \( H \) is diagonal, the
condition in Proposition~\ref{prop:weight-matrix-condition} cannot be satisfied
in general. 

If \( W \) and \( H \) are diagonal, we can consider the optimization procedure
as fitting \( d \) separate \( 1 \)-dimensional base learners at each
iteration. More precisely, Equation \eqref{eq:tgb-direction-diagonal} simplifies
to the following optimization problem for each dimension \( j \):
\[
   \widehat{b}_{k+1} ^{(j)} = \operatorname*{arg\,min}_{b ^{(j)} \in \mathcal{B}}
   \,\frac{1}{n} \sum_{i=1}^n w _{j j}(x_i, y_i)(h_{j j}(x_i, y_i) g
  _{\widehat{\theta} _{k}}^{(j)}(x_i, y_i) - b ^{(j)}(x_i))^2,
\]
The order of how these base learners are fitted depends on
the update rule, e.g., \( (i)-(iv) \).
Additionally, if the base learners are regression trees, the results from
Corollary~\ref{cor:weight-matrix-condition-scalar} apply to each dimension
separately. 

Thus, in this particular case, the condition in
Corollary~\ref{cor:weight-matrix-condition-scalar} becomes \( w _{j j }(x,y) =
c_j h _{j j }(x,y) ^{-1} \) for all \( j = 1, \ldots , d\). If we additionally
desire each dimension to contribute equally in 
\eqref{eq:tgb-direction-diagonal}, then \( c_j = c \) for all \( j \) and,
without loss of generality, we can choose \( c = 1 \).

\section{Natural Gradient Boosting}
\label{sec:natural-gradient-boosting}

A special case of TGB is natural gradient boosting  (NGB), motivated by the natural
gradient descent method of \cite{amari1998natural}. For NGB the
descent direction corresponding to \eqref{eq:tgb-direction} is given by 
\begin{align}
   \label{eq:ngb-objective}
   \underset{h \in \mathcal{H}}{\min}\, \widehat{\mathbb{E}} _{ n }\left[ 
   \nabla _{\theta } \ell (\theta(X); Y) ^\TT
    h(X)\right] + \frac{1}{2} \widehat{\mathbb{E}} _{ n }\left[ h(X) ^\TT
    \calI(\theta) h(X) \right],
\end{align}
where $\calI(\theta)$ is the Fisher information matrix (FIM) at $\theta$ and 
\( \mathcal{H} \) is a class of directions. The optimal direction is given by 
\begin{align}
  \label{eq:natural-gradient}
  h ^{*}(x) = \calI(\theta) ^{-1} \nabla _{\theta } \ell (\theta(x);y),
\end{align}
which is the natural gradient of the loss function; see
\cite{amari1998natural}[Theorem 1]. 

Consequently, by comparing \eqref{eq:natural-gradient} with \eqref{eq:tgb-direction} for the TGB we see that we should use 
$W(x)=\mathcal{I}(\widehat{\theta}_k(x))$ and
$H(x)=\calI(\widehat{\theta}_k(x))^{-1}$. This is what we will refer to as the weighted NGB (WNGB).

From the discussions in Section~\ref{sec:tgb-trees} and
Proposition~\ref{prop:weight-matrix-condition}, it is clear that when
regression trees are used as base learners, the correlation in
\eqref{eq:tree-correlation} is non-negative, resulting in the empirical loss
being non-increasing in each iteration given sufficiently small step sizes. Further,
the leaf values of the regression trees are given by
\[
  \widehat{c}_j = \left( \sum_{i : x_i \in \mathbb{A}_j}
  \calI(\widehat{\theta}_k(x_i)) \right)^{-1} \left( \sum_{i : x_i \in
  \mathbb{A}_j} \nabla_\theta
  \ell(\widehat{\theta}_k(x_i); y_i) \right).
\]
This is equivalent to the regression trees produced by XGBoost
\citep{chen2016xgboost}, except for that XGBoost uses the Hessian of
the unit loss, i.e.~the observed FIM, whereas WNGB
uses the expected FIM. Moreover, the corresponding regularized version
of XGBoost is given by replacing the FIM with a regularized version of the FIM,
i.e., \( \mathcal{I} \rightarrow \mathcal{I} + \lambda I \), where \( I \) is
the identity matrix and \( \lambda > 0 \) is a regularization parameter. The
interpretation of regularization is therefore a way of adding curvature to flat
regions of the geometry and additionally controlling the magnitude of the
leaf values.

Furthermore, a popular boosting procedure based on natural gradients is NgBoost,
see \cite{duan2020ngboost}. This procedure, however, differs from the WNGB
described above, since it uses unweighted regression to fit base learners. That
is, NgBoost corresponds to TGB with
$H(x) =\calI(\widehat{\theta}_k(x))^{-1}$ and $W(x) = I_d$. Based on the
discussions above, the method is geometrically inconsistent, since it
corresponds to fitting the base learner to the natural gradient while distances
are measured using the Euclidean metric. 

Furthermore, when regression trees are used as base learners the results in
Proposition~\ref{prop:weight-matrix-condition} imply that the NgBoost procedure
does not guarantee loss improvement in each iteration. That is, the method may
stop improving since \eqref{eq:correlation-condition} may not hold. However,
showing when \eqref{eq:correlation-condition} does not hold depends on the particular sample and configuration
used in the boosting procedure. This is studied in the following section.

\subsection{Loss improvement issues in NgBoost}

We continue with an example where NgBoost produces a predictor when \eqref{eq:correlation-condition} does not hold.

\begin{example}[Failure of positive correlation]
\label{example:ngb-no-improvement}

Consider a Poisson model with mean parametrization
$\theta(x)=\mu(x)$. Let the unit loss be
\[
  \ell(\mu;y) := \mu-y\log\mu 
\]
with per-observation gradient (in the $\mu$-coordinate)
\[
  g_i:=\frac{\partial}{\partial \mu}\ell(\mu;y_i)\Big|_{\mu=\mu(x_i)}=1-\frac{y_i}{\mu(x_i)}.
\]
Since $\calI(\mu)=1/\mu$, we have $H_i=\calI(\mu(x_i))^{-1}=\mu(x_i)$, giving
natural gradients to be used as pseudo-responses given by
\[
  \widetilde{g}_i=H_i g_i=\mu(x_i)-y_i.
\]
Consider the situation with $n=3$ and a depth-1 regression tree with leaf regions
$A_1=\{x_1,x_2\}$ and $A_2=\{x_3\}$, and set
\[
  (\mu(x_1),y_1)=\bigl(\tfrac12,0\bigr),\qquad (\mu(x_2),y_2)=(2,3),\qquad (\mu(x_3),y_3)=(1,1).
\]
Then
\[
  (g_1,g_2,g_3)=\Bigl(1,-\tfrac12,0\Bigr),\qquad
    (\widetilde{g}_1,\widetilde{g}_2,\widetilde{g}_3)=\Bigl(\tfrac12,-1,0\Bigr).
\]
With the NgBoost choice $W(x):=1$, the approximation step
\eqref{eq:tgb-direction} fits $\widehat
b(x)=a_1\mathbf{1}_{A_1}(x)+a_2\mathbf{1}_{A_2}(x)$ by unweighted least
squares resulting in:
\[
  a_1=\frac{\widetilde{g}_1+\widetilde{g}_2}{2}=-\tfrac14,\qquad a_2=\widetilde{g}_3=0,
\]
and consequently the correlation is given by
\[
\widehat{\mathbb{E}}_n\!\left[g(X)\widehat{b}(X)\right]
=\frac{1}{3}\sum_{i=1}^3 g_i\,\widehat{b}(x_i)
=\frac13\Bigl(1\cdot\bigl(-\tfrac14\bigr)+\bigl(-\tfrac12\bigr)\cdot\bigl(-\tfrac14\bigr)+0\Bigr)
=-\frac{1}{24}<0.
\]
\vspace{2mm}
\end{example}
Note that, since the unit loss in the example above is convex, by Proposition
\ref{prop: loss improvement} the negative correlation implies that there is no
step size that can be chosen to improve the loss.  

Although the example above is simple, it illustrates that NgBoost does not
guarantee loss improvement. To further illustrate this point, we
continue with a small simulation study.

\begin{example}[Simulation study]
Consider the same Poisson model as in Example~\ref{example:ngb-no-improvement},
but with a mean parameter which is piecewise constant with a heterogeneity gap,
which is given by
\[
  \mu(x) =
   \begin{cases}
    \bar{\mu}, & x_1\leq 0.5, \\
    \bar{\mu} (1 + r) , & x_1>0.5,
  \end{cases}
\]
where $\bar\mu \in \left\{ 0.02, 0.5, 5, 50 \right\}$ and $r \in \left\{ 0.5, 2,
5, 10, 50, 200 \right\}$.

We draw $n = 1000$  i.i.d., samples \( \left\{
  (X_i, Y_i) \right\} _{i=1}^n 
  \) where \( X_i \in [0,1]^5 \) and \( X _{i, j } \sim\mathrm{Uniform}(0,1)\)
are i.i.d.\ for \( j = 1, \ldots , 5 \) and \( Y_i \mid X_i
\sim\mathrm{Poisson}(\mu(X_i)) \). 
Starting from a constant initialization $\widehat{\mu}_0 =\frac{1}{n} 
\sum_{i=1}^{n} y_i$ we fit a depth-1 NgBoost regression tree updated with a
line search. A second regression tree is fitted to investigate whether the
correlation $\widehat{\mathbb{E}}_n[g ^{\TT} b]$ is non-negative.  We repeat
the experiment $M = 300$ times and record the frequency of non-positive correlation for 
different configurations \((\bar{\mu}, r)\) in Table~\ref{tab:failure_frequency}.

We perform our analysis at iteration \( k=1 \) since the natural gradients used
for fitting the first tree are constant multiples of the gradients, i.e., \(
\widetilde{g}_i = \bar{\mu}_0 g_i \) and therefore the
correlation is always non-negative for the first tree (\( k=0 \)).

From the results in Table~\ref{tab:failure_frequency}, we can conclude that
NgBoost can fail to find a descent direction, and that this happens more
frequently when the heterogeneity gap \( 1 + r \) is large. Furthermore, the failure rate
does not depend on the baseline level \( \bar{\mu} \).
\begin{table}[h!]
\centering
\caption{Empirical NgBoost failure rates across $M = 300$ replicates as a
  function of the heterogeneity gap $1 + r$ and the baseline $\bar{\mu}$.
  Each cell in the table reports the percentage of experiments for which
  the empirical descent inner product $\widehat{\mathbb{E}}_n[g ^{\TT} b]$
  is non-positive.
}
\label{tab:failure_frequency}
\small
\begin{tabular}{lrrrrrr}
\toprule
$\bar\mu$ $\backslash$ $r$ & 0.5 & 2 & 5 & 10 & 50 & 200 \\
\midrule
$0.02$ & 0.0\% & 0.0\% & 0.3\% & 3.0\% & 13.7\% & 23.3\% \\
$0.5$  & 0.0\% & 0.0\% & 0.0\% & 1.3\% & 14.7\% & 25.0\% \\
$5$    & 0.0\% & 0.0\% & 0.0\% & 1.3\% & 13.7\% & 22.3\% \\
$50$   & 0.0\% & 0.0\% & 0.7\% & 0.7\% & 13.0\% & 21.3\% \\
\bottomrule
\end{tabular}
\end{table}

Next, we consider the situation when we perform boosting according to NgBoost with a fixed learning rate
\( \gamma=0.1 \). We record the failure rates for each run and average the
results over \( M = 50 \) replicates. The results are shown in
Figure~\ref{fig:failure_boosting_path}.

We find that NgBoost does not fail in the first iterations as it gradually captures the step in $x_1$. 
Once this signal has been fitted, failures appear and their frequency depends on the
heterogeneity gap: for $r = 200$ the failure rate rises to about $65\%$ of the
iterations and then slowly decreases, for $r = 10$ it stabilizes at about
$35$--$40\%$, and for $r = 0.5$ no failures occur for at least \( 300 \)
boosting iterations. We use a fixed learning rate instead of a line search 
since the line search rejects all updates with non-positive correlation.

\begin{figure}[h!]
\centering
\includegraphics[width=0.7\textwidth]{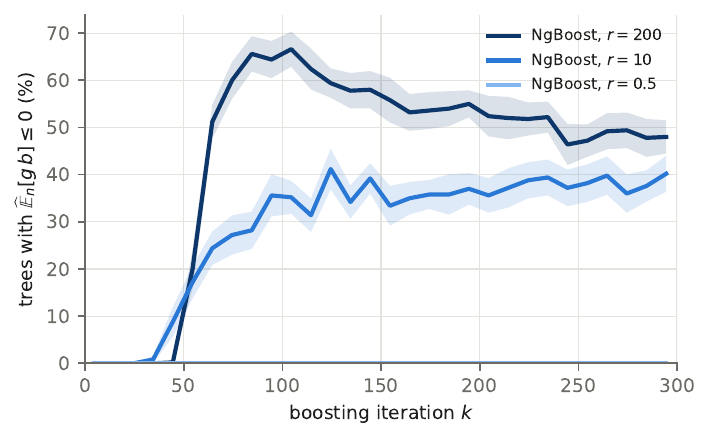}
\caption{Fraction of boosting iterations in which NgBoost fails to find a
  descent direction, $\widehat{\mathbb{E}}_n[g ^{\TT} b] \le 0$, for
  $\bar\mu = 5$ and $r \in \{0.5, 10, 200\}$. Each replicate starts from the
  constant initialization and uses depth-$1$ trees with a fixed learning rate
  $0.1$. Rates are averaged over $M = 50$ replicates and blocks of $10$
  iterations; the bands are $95\%$ confidence intervals. For $r = 0.5$ the failure rate is zero throughout.}
\label{fig:failure_boosting_path}
\end{figure}

\end{example}

\section{Exponential dispersion family and natural gradient boosting}
\label{sec:edf-ngb}

A canonical example of multi-parameter boosting discussed in
Section~\ref{sec:tgb-multi-parameter} is the case of natural gradient boosting
(WNGB) applied to maximum likelihood estimation for estimating the parameters of an
exponential dispersion family (EDF). In particular, in this setting the FIM is
diagonal and calculations simplify considerably.

Probability distributions for exponential dispersion family (EDF) models are
characterized by their density function parametrized by the canonical parameters
$\eta \in \mathbb{R}^d$ and dispersion parameter $\lambda \in \mathbb{R}_+$
according to
\begin{align*}
  p(y; \eta, \lambda) = \exp \left\{ \lambda ( y^\TT\eta -  \kappa (\eta ) ) +
  a(y, \lambda ) \right\},
\end{align*}
where $\kappa (\eta )$ is the \textit{cumulant generating function} which is
convex and such that
\begin{align}
  \label{eq:edf-mean-parameter}
  \kappa '(\eta ) =  \mathbb{E}\left[ Y \right] := \mu,
\end{align}
and $a(y,\lambda )$ a function normalizing the density; see \cite{jorgensen1987exponential}.

The two most common parametrizations of EDFs are the canonical parametrization $\theta =
\left[ \eta, \lambda \right] ^\TT$ and the mean-dispersion
parametrization $\vartheta = \left[ \mu, \lambda \right] ^\TT$, where
$\mu$ is the mean parameter defined according to \eqref{eq:edf-mean-parameter}.
Although it is possible to treat general EDFs and general link functions
$\vartheta(\theta)$, we restrict attention to EDFs in the 2-dimensional
situation with a univariate mean-parameter. Specifically, we assume \[
  \vartheta(\theta)=\big[\vartheta^1(\eta),\vartheta^2(\lambda)\big]^{\mathsf T},
\]
for differentiable $\vartheta$. Before proceeding with boosting using natural
gradients, we first provide a number of elementary results for EDFs.

The negative log-likelihood for EDFs is given by
\[
  \ell (\theta ; y) = \lambda ( \kappa (\eta ) - y\eta ) -
  a(y, \lambda ),
\]
and the corresponding gradient and FIM w.r.t.~the canonical parametrization $\theta = \left[ \eta, \lambda
\right] ^\TT$ are given by the following proposition.
\begin{proposition}
  \label{prop:edm-multi-parameter}
  Let $p(y; \theta )$ be the density of an EDF, and let $\ell (\eta, \lambda; y) :=
  -\log p (y; \eta, \lambda )$. The gradient and FIM 
  w.r.t.~$\theta =  \left[ \eta, \lambda \right]^\TT$ are given by 
  \[
    \nabla_{\theta} \ell(\theta ; y) =
    \begin{bmatrix}
      \lambda ( \kappa '(\eta ) - y ) \\
      \kappa (\eta ) - y\eta - a'(y, \lambda)
    \end{bmatrix}, 
    \quad
    \calI(\theta) =
    \begin{bmatrix}
      \lambda \kappa ''(\eta ) & 0 \\
      0 & - \mathbb{E} \left[ a''(Y,
      \lambda ) \right]
    \end{bmatrix},
  \]
  where $a'(y, \lambda ) := \frac{\partial a(y, \lambda )}{\partial \lambda
  }$ and $a''(y, \lambda ) := \frac{\partial^2 a(y, \lambda )}{\partial \lambda
  ^2 }$.
\end{proposition}
Note that Proposition~\ref{prop:edm-multi-parameter} immediately gives us that the FIM is positive semi-definite: $\lambda \kappa''(\eta) \geq 0$ since $\lambda \in
\mathbb{R}_+$ and $\kappa$ is convex, and $- \mathbb{E} \left[ a''(Y,
\lambda ) \right] \geq 0$ for common EDFs (see
Table~\ref{tab:edf_lambda_second_deriv}). Also note that for the Poisson
distribution $- \mathbb{E} \left[ a''(Y,
\lambda ) \right] = 0$, reflecting the absence of a separate dispersion
parameter. Note that in Table~\ref{tab:edf_lambda_second_deriv} the Negative
Binomial distribution is not listed. The reason for this is that it belongs to
the 1-parameter EDF, but is not a member of the 2-parameter EDF.
\begin{table}[ht]
\centering
\renewcommand{\arraystretch}{1.5}
\caption{Closed-form $\frac{\partial^2 \ell (\theta) }{\partial \lambda ^2}$ for
selected exponential dispersion families. Here $\psi_1$ is the trigamma function.}
\begin{tabular}{lll}
\toprule
\textbf{EDF} &
\textbf{$a (y, \lambda)$} &
\textbf{$\frac{\partial^2 \ell}{\partial \lambda^2} = - \mathbb{E} \left[
a''(Y, \lambda)  \right]$} \\
\midrule
Normal
& $ \frac{1}{2}\log\lambda-\frac{\lambda y^2}{2}$
& $ \frac{1}{2\lambda^2} > 0 $ \\
Poisson
& $-\log(y!)$
& $0$ \\
Gamma
& $(\lambda-1)\log y-\log\Gamma(\lambda)+\lambda \log \lambda$
& $\psi_1(\lambda)-\frac{1}{\lambda}> 0 $ \\
Inverse Gaussian
& $\frac{1}{2}\log\lambda-\frac{\lambda}{2y}$
& $\frac{1}{2\lambda^2} > 0 $\\
\bottomrule
\end{tabular}
\label{tab:edf_lambda_second_deriv} 
\end{table}

For other parametrizations $\vartheta(\theta )$ of EDFs we use the multivariate
chain rule to obtain the corresponding gradients and FIMs, which is summarized
in the following result.
\begin{proposition}
  \label{prop:edf-general-parametrization}
  Let $p(y; \vartheta)$ be an EDF, where $\vartheta(\theta )$ is as described above
  and denote the Jacobian $J = \frac{\partial \theta }{\partial \vartheta}$. Let
  $\ell (\vartheta; y) := -\log p (y; \vartheta )$. Then, 
  \begin{align*}
    \nabla_{\vartheta} \ell(\vartheta; y) &= J ^\TT \nabla_{\theta} \ell(\theta; y), \\
    \calI(\vartheta ) &= J ^\TT \calI(\theta )
    J + 
    \sum_{i=1}^{2}\mathbb{E} _{  }\left[ \frac{\partial \ell (\theta; Y
    )}{\partial\theta ^{i}} \right]
        D ^{(i)}(\vartheta),
  \end{align*}
  where $\ell(\theta; y)$ and $\calI(\theta)$ are given in Proposition
  \ref{prop:edm-multi-parameter} and $D ^{(i)} = \nabla ^{2} _{\vartheta} \theta^{i}$
  is the Hessian of the $i$th component of $\theta$ w.r.t.~$\vartheta$. In
  particular, if $\mathbb{E}\bigl[\nabla_{\theta}\ell(\theta;Y)\bigr] = 0$, then
  $\calI(\vartheta) = J^\TT\calI(\theta)J$.
\end{proposition}

Furthermore, by using the above results, the natural gradients for general parametrizations of EDFs are
given by the following corollary.
\begin{corollary}
  \label{cor:edf-multi-parameter-ng}
  Assume the same setting as in Proposition
  \ref{prop:edf-general-parametrization}. The natural gradient of
  $\ell(\vartheta; y)$ w.r.t.~$\vartheta$, $\widetilde{\nabla}_{\vartheta}\ell(\vartheta;y)
        := \calI(\vartheta)^{-1}\nabla_{\vartheta}\ell(\vartheta;y)$, is given by
  \begin{enumerate}[(i)]
    \item If\/ $\mathbb{E}\bigl[\nabla_{\theta}\ell(\theta;Y)\bigr] = 0$,
      \begin{align*}
        \widetilde{\nabla}_{\vartheta}\ell(\vartheta;y)
        = 
        \begin{bmatrix}
          \dfrac{\kappa'(\eta)-y}{\kappa''(\eta)\,(\vartheta^{1})'(\eta)} \\[14pt]
          \dfrac{
            \bigl(\kappa(\eta)-y\eta-a'(y,\lambda)\bigr)(\vartheta^{2})'(\lambda)
          }{
            -\mathbb{E}\bigl[a''(Y,\lambda)\bigr]\,((\vartheta^{2})'(\lambda))^{2}
          }
        \end{bmatrix}.
      \end{align*}
    \item If\/ $\mathbb{E}\bigl[\nabla_{\theta}\ell(\theta;Y)\bigr] \neq 0$,
      \begin{align*}
        \widetilde{\nabla}_{\vartheta}\ell(\vartheta;y)
        = 
        \begin{bmatrix}
          \dfrac{\kappa'(\eta)-y}{\kappa''(\eta)\,(\vartheta^{1})'(\eta)} \\[14pt]
          \dfrac{
            \bigl(\kappa(\eta)-y\eta-a'(y,\lambda)\bigr)(\vartheta^{2})'(\lambda)
          }{
            -\mathbb{E}\bigl[a''(Y,\lambda)\bigr]\,((\vartheta^{2})'(\lambda))^{2}
            +\mathbb{E}\bigl[\kappa(\eta)-Y\eta-a'(Y,\lambda)\bigr]
            \,(\vartheta^{2})''(\lambda)
          }
        \end{bmatrix}.
      \end{align*}
  \end{enumerate}
  where $\calI(\theta)$ and $J$ are given in Proposition
  \ref{prop:edf-general-parametrization}.

  Consequently, if $\vartheta(\theta) = \left[ \mu, \lambda \right] ^{\TT}$, the
  mean-dispersion parametrization, then
  \begin{align*}
  \widetilde{\nabla} _{\vartheta} \ell(\vartheta; y) =
    \begin{bmatrix}
      \left( \mu - y \right) \\[6pt]
      \dfrac{\kappa (\eta ) - y \eta - a'(y,\lambda)}{- \mathbb{E} \left[
      a''(Y,\lambda )\right]}
      \end{bmatrix}.
  \end{align*}
  Furthermore, if $\vartheta(\theta) = \left[ \eta, \lambda \right] ^{\TT}$, the
  canonical parametrization, then
  \begin{align*}
    \widetilde{\nabla}_{\vartheta}\ell(\vartheta;y)
    =
    \begin{bmatrix}
      \dfrac{\kappa'(\eta)-y}{\kappa''(\eta)}\\[10pt]
      \dfrac{\kappa(\eta)-y\eta-a'(y,\lambda)}{-\mathbb{E}\left[a''(Y,\lambda)\right]}
    \end{bmatrix}.
  \end{align*}
\end{corollary}
  The proof of Corollary~\ref{cor:edf-multi-parameter-ng} follows directly from the definition of the natural gradient in
  \eqref{eq:natural-gradient} and Proposition~\ref{prop:edf-general-parametrization}
  together with the fact that for $\vartheta(\theta)= \left[ \mu, \lambda
  \right] ^{\TT}$, that $( \vartheta ^{1} )'(\eta )= 1/\kappa ''(\eta )$ and
  $\vartheta_2'(\lambda )
  = 1$.

If we return to the discussion of boosting using natural gradients for EDFs,
since NgBoost corresponds to TGB with the choice of $H$ given by
$H(x)=\calI^{-1}(\widehat{\theta}_k(x))$ and $W(x)=I_d$ and the discussion in
Section~\ref{sec:tgb-multi-parameter}, the objective  \eqref{eq:tgb-direction}
for NgBoost is given by
\[
  \operatorname*{arg\,min}_{b \in  \mathcal{B}}\, 
  \sum_{i=1}^{n} \left(\widetilde{\nabla}_{\vartheta}\ell
  ^{(1)}(\vartheta(x_i);y_i) - b ^{(1)}(x_i) \right) ^{2} + 
  \sum_{i=1}^{n} \left(\widetilde{\nabla}_{\vartheta}\ell
  ^{(2)}(\vartheta(x_i);y_i) - b ^{(2)}(x_i) \right) ^{2}.
\]
Since \( \widetilde{\nabla}_{\vartheta}\ell^{(1)}(\vartheta(x);y) \) does not
depend on \( \vartheta^{(2)} \), the first term in the objective above is
independent from \( \vartheta ^{(2)}\). We call this property \textit{sequential
separability}. 

A consequence of sequential separability is that the first term in the objective
above can be optimized first independent of the second term producing an
estimator \( \widehat{b}^{(1)}(x) \). Then, in a second step, use \( \widehat{b}^{(1)}(x) \) to
optimize the second term in the objective to produce an estimator \(
\widehat{b}^{(2)}(x) \), which motivates using individual base learners for each
dimension.

However, this property does not hold for WNGB procedure in general, since the
weight matrix $W$ is chosen to be the FIM which introduces dependencies between
the two terms.

Based on the discussion in Section~\ref{sec:tgb-trees}, although the sequential
separability property may be used to improve the computational efficiency of the
optimization for general base learners, for tree-based base learners, it does
not necessarily improve the in-sample loss. 

\section{Numerical illustrations on real datasets}
\label{sec:experiments}

In the numerical illustrations we focus on the special case of TGBs given by the
WNGB procedure. We evaluate the WNGB on six benchmark datasets drawn from the
UCI repository and actuarial science. Each dataset is modelled using an EDF
model, where the model is chosen to reflect the nature of the response variable.
The datasets and the corresponding EDF models are summarized in
Table~\ref{tab:datasets}.

\begin{table}[h!]
\centering
\caption{Real datasets and the assumed distributional model.}
\label{tab:datasets}
\small
\begin{tabular}{lllll}
\toprule
Dataset & Target & $n$ & Distribution & Parametrization \\
\midrule
California Housing & Median house value        & 20{,}640  & Gaussian  & $(\mu,\,\log\sigma)$ \\
Energy Efficiency  & Heating load              & 768       & Gaussian  & $(\mu,\,\log\sigma)$ \\
Bike Sharing       & Hourly rental count       & 17{,}379  & Poisson   & $\log\lambda$ \\
freMTPL2sev        & Insurance claim severity  & 26{,}639  & Gamma     & $(\log\mu,\,\log\phi)$ \\
Naval Propulsion   & Turbine decay coefficient & 11{,}934  & Gamma     & $(\log\mu,\,\log\phi)$ \\
Wine Quality       & Quality score (0--10)     & 1{,}599   & Neg.\ Bin.\ & $(\log\mu,\,\log r)$ \\
\bottomrule
\end{tabular}
\end{table}
The mean \( \mu  \) and dispersion \( \phi  \) (excluding the
Poisson model) parameters of the EDF models are estimated using maximum likelihood estimation
with GBM, NGB and WNGB using the negative log-likelihood as the unit loss. For
all datasets, we split the data into training and test sets with a \( 90/10 \)
split, and we estimate each dimension using dimension-specific regression trees as base
learners. In the implementation we use procedure \( (i) \) from
Section~\ref{sec:tgb-multi-parameter}.

For each regression tree, we use a
maximum depth of \( 3 \), minimum samples per leaf of \( 50 \), and a step size
chosen from a line-search, where the step-size is determined by iterating \(
\gamma _{k} = 2^{-(k-1)} \) for \( k = 1, \ldots, 20 \), and chosen as the
largest \(  \gamma _{k} \) that yields a loss improvement. If no improvements
are found for any \( k \), we set \( \gamma _{k} = 0 \) and stop the boosting
procedure. Further, the number of boosting iterations is determined by early
stopping via \( 5 \)-fold cross validation where we choose the mean optimal
number of boosting iterations \( M^* \) across the folds. Given the tree-parameters, the final predictor is obtained by applying the WNGB using these parameters to the full training set using \( M^* \) boosting iterations. This procedure is
repeated \( 20 \) times with different random seeds and we report
the mean and standard deviation of the test negative log-likelihood (NLL) and
the mean number of boosting iterations \( M^* \) in
Table~\ref{tab:results_real}. 

\begin{table}[h!]
\centering
\begin{tabular}{lcccccc}
\toprule
  & \multicolumn{2}{c}{GBM} & \multicolumn{2}{c}{NgBoost} & \multicolumn{2}{c}{WNGB} \\
\cmidrule(lr){2-3} \cmidrule(lr){4-5} \cmidrule(lr){6-7}
 & NLL & $M^*$ & NLL & $M^*$ & NLL & $M^*$ \\
\midrule
California Housing & 0.865 $\pm$ 0.066 & 21 & $\mathbf{0.633}$ $\pm$ 0.041 & 40 & 0.647 $\pm$ 0.050 & 36 \\
Energy Efficiency  & 2.319 $\pm$ 0.261 & 109 & 2.002 $\pm$ 0.153 & 9 & $\mathbf{1.712}$ $\pm$ 0.665 & 38 \\
Bike Sharing       & 9.997 $\pm$ 0.569 & 291 & 9.588 $\pm$ 0.619 & 169 & $\mathbf{8.889}$ $\pm$ 0.480 & 281 \\
freMTPL2sev        & $\mathbf{8.716}$ $\pm$ 0.224 & 6 & 8.776 $\pm$ 0.215 & 6 & 8.773 $\pm$ 0.200 & 4 \\
Naval Propulsion   & $-$2.766 $\pm$ 0.072 & 17 & $-$2.741 $\pm$ 0.068 & 14 & $\mathbf{-2.800}$ $\pm$ 0.098 & 16 \\
Wine Quality       & 1.849 $\pm$ 0.007 & 186 & $\mathbf{1.835}$ $\pm$ 0.005 & 12 & 1.835 $\pm$ 0.005 & 18 \\
\bottomrule
\end{tabular}
\caption{Test NLL (mean $\pm$ std) and mean $M^*$ on real datasets.
  Lower is better; best method per row in \textbf{bold}.}
\label{tab:results_real}
\end{table}

The results in Table~\ref{tab:results_real} suggest that the failure rate of
NgBoost can also be seen on real datasets. For instance for the Energy
Efficiency dataset, NgBoost stops early due to the correlation condition
failing, which results in a lower number of boosting iterations. In comparison,
WNGB is able to continue boosting and achieves a lower test NLL. Similar effects
can be seen on the Bike Sharing dataset.

\section{Concluding remarks}
\label{sec:conclusion}
The main idea of this paper is to provide a unifying framework for analysing boosting
methods, using the TGB framework, by viewing the methods as transformed gradient
descent methods. In this way the problem is reduced to identifying conditions
and properties of the $H$-matrices used to transform gradients, and the related
weight matrices $W$. This framework becomes particularly useful when considering
tree-based boosting procedures, where the results become simple and explicit. 

Furthermore, the TGB framework provides a geometric interpretation of boosting
and, consequently, an interpretation of the regularization used in XGBoost and
how it relates to improving the conditioning of the Hessian. For the loss to
improve when using tree-based base learners, unless negative step-sizes are
allowed, the Hessian must be positive definite, which is not guaranteed for
general unit losses. This is an important and underdiscussed issue when
using XGBoost. The regularization parameter can be used as a tuning knob to lift
the Hessian, and made large enough to ensure positive definiteness, at the cost
of biasing the update towards standard gradient descent.

Finally, although EDFs are used in many practical applications, in the
multidimensional setting, when the dispersion parameter is not constant, the
negative log-likelihood is generally not convex. This poses a challenge for
consistency of boosting methods. On the other hand, distributions in
the exponential family are convex under the canonical parameterization, and are
re-parametrizations of the exponential dispersion family. This suggests that
EFs may be a more suitable model class to consider in the multidimensional setting. We leave this
as an open question for future work.
\vspace{3mm}

\noindent The source code for the numerical illustrations is available at:
\begin{center}
\url{https://github.com/taariqnazar/transformed-gradient-boosting.git}.
\end{center}

\subsection*{Funding}

M.~Lindholm was supported by the SCOR Foundation For Science under Grant
``Individual multi-state health modelling using machine learning and LLMs''.

\subsection*{Disclosure statement}
The authors report there are no competing interests to declare.

\subsection*{Declaration of generative AI use}
Generative AI, in particular Claude Opus 5.5, was used to structure and refine
the supplementary code and refine language usage in the manuscript.

\subsection*{Data availability statement}

All datasets used in this study are publicly available. The Energy Efficiency
(\url{https://doi.org/10.24432/C51307}), Bike Sharing
(\url{https://doi.org/10.24432/C5W894}), Condition Based Maintenance of Naval
Propulsion Plants (\url{https://doi.org/10.24432/C5K31K}) and Wine Quality
(\url{https://doi.org/10.24432/C56S3T}) datasets are available in the UCI
Machine Learning Repository. The California Housing dataset originates from the
StatLib repository and was accessed through scikit-learn. The freMTPL2sev
dataset is available in the R package CASdatasets and
on OpenML (\url{https://www.openml.org/d/41215}).

\renewcommand{\harvardurl}[1]{\url{#1}}

\bibliographystyle{agsm}
\bibliography{refs}

\end{document}